\pdfoutput=1
\documentclass[runningheads]{llncs}

\usepackage[T1]{fontenc}
\usepackage{graphicx}
\usepackage{booktabs}
\usepackage{amsmath}
\usepackage{amssymb}
\usepackage{xcolor}
\usepackage{hyperref}
\usepackage{color}

\begin{document}

\title{Training-Free Label Ranking with Tabular Foundation Models}
\titlerunning{Training-Free Label Ranking}

\author{Goran Ore\v{s}ki}
\authorrunning{G. Ore\v{s}ki}
\institute{Department of Informatics, Juraj Dobrila University of Pula, Pula, Croatia\\
\email{goreski@unipu.hr}}

\maketitle

\begin{abstract}
Label ranking predicts, for each instance, a ranking of a fixed set of labels. Its methods have been refined for more
than fifteen years on a standard benchmark, from pairwise decomposition and instance-based learning to forests,
boosting and ensembles of distance-based trees. We show that a tabular foundation model, TabPFN, used without any
training or tuning as the base learner of the two classic reductions, pairwise comparison and label-wise regression,
ranks ahead of these methods. Compared with the published results under their own protocol, it achieves the best
average rank in all four Friedman tests of our study, with complete training rankings and with 30\% and 60\% of the
training labels removed, and it is significantly better than every method reported on all 21 datasets of the
benchmark. In the same reduction, its advantage over gradient boosting grows as supervision becomes sparser, from 0.026
in Kendall's $\tau$ with complete rankings to 0.048 with 60\% of the labels removed, and with a tenth of the training
rows its lead is about twice as large as with all of them. The advantage holds against gradient boosting tuned on the
training rows, and a second foundation model, TabICLv2, performs on par with TabPFN. TabPFN's pairwise
probabilities have the lowest Brier score, and additions specific to label ranking, such as pooling all comparisons in
one model, completing incomplete rankings or fine-tuning on the task, add little to its in-context learning. We release
the code and a table of published results checked against the original papers.

\end{abstract}

\section{Introduction}
\label{sec:intro}

Label ranking learns a mapping from instances to rankings of a fixed, finite set of labels
\cite{vembu2010label,hullermeier2008label}. It generalises multi-class classification, where only the top label
matters, and arises wherever preferences over a fixed set of alternatives depend on the context, from recommending
algorithms for a new dataset to ranking gene-expression measurements in biology. Since the work of H\"ullermeier et
al.~\cite{hullermeier2008label} and Cheng et al.~\cite{cheng2009decision}, label ranking methods have been compared on a
common benchmark of 21 datasets. The field has produced reductions to binary classification and to regression
\cite{hullermeier2008label,cheng2013labelwise}, instance-based methods built on the Mallows and Plackett--Luce models
\cite{cheng2009decision,cheng2010label}, label ranking trees and their ensembles
\cite{cheng2009decision,aledo2017tackling,zhou2018random,rodrigo2024ensembles}, boosting \cite{dery2020boostlr},
oblique trees \cite{rodrigo2024oblique}, probabilistic graphical models \cite{rodrigo2021mixture} and structured
prediction \cite{korba2018structured,fotakis2022label}. Progress on the benchmark has been steady but incremental.

Meanwhile, tabular foundation models have changed supervised learning on small tables. TabPFN
\cite{hollmann2023tabpfn,hollmann2025accurate} is a transformer pre-trained on millions of synthetic datasets to
predict the labels of test rows from a training set given in its context. It needs no gradient step and no tuning on
the task, and it is among the strongest methods on current tabular benchmarks \cite{erickson2025tabarena}. Label ranking datasets are small to
medium tables, and the classic reductions turn a ranking problem into binary classification or regression problems,
exactly the tasks such models were pre-trained for. Yet, to our knowledge, no tabular foundation model has been
evaluated for label ranking.

We close this gap with a careful empirical study. We use TabPFN-3.5 \cite{jaeger2026tabpfn35} as the base learner of
ranking by pairwise comparison (RPC) and of label-wise regression (LW), without changing either, and compare it with
the published methods on the standard benchmark under their own protocol, both with complete training rankings and
with 30\% and 60\% of the training labels removed. To separate the contribution of the foundation model from that of
the reduction, we run the same reduction with gradient boosting (LightGBM \cite{ke2017lightgbm}), with fixed and with
tuned settings, and repeat the main experiments with a second foundation model, TabICLv2. The statistical
tests, the methods that enter them and the claims that may follow were fixed before the experiments were run. Our
contributions are:
\begin{itemize}
\item A training-free label ranker: TabPFN within RPC and LW, without training, tuning or any change specific to
label ranking.
\item The best average rank in all four Friedman tests against the published methods, with complete and with
incomplete training rankings. TabPFN is significantly better than every method reported on all 21 datasets, and than
most methods in the other tests.
\item Evidence that the gain comes from the foundation model: in the same reduction, TabPFN beats gradient boosting,
with fixed or tuned settings, by a margin that grows as labels or training rows are removed, and a second foundation
model, TabICLv2, performs on par with it.
\item Analyses of what does and does not help: TabPFN's pairwise probabilities have the lowest Brier score; pooling all
comparisons and completing rankings help only where pairs are sparse; fine-tuning on the task adds nothing to
in-context learning.
\item A table of published results checked against the original papers, which corrects errors in an earlier
compilation, and code that reproduces every number in this paper.
\end{itemize}

\section{Related Work}
\label{sec:related}

\subsection{Label Ranking}

Let $\mathcal{L} = \{\lambda_1, \dots, \lambda_K\}$ be a set of labels. A ranking of $\mathcal{L}$ is a permutation
$\pi$, where $\pi(i)$ is the position of $\lambda_i$ and position 1 is the top. Given training pairs $(x_n, \pi_n)$,
label ranking learns a function $h$ that maps an instance $x$ to a ranking \cite{vembu2010label}, usually evaluated by
Kendall's $\tau$ \cite{kendall1938new} between the predicted and the true ranking.

\emph{Reductions} split the problem into standard ones. Ranking by pairwise comparison (RPC) learns one binary
classifier per pair of labels and ranks the labels by their weighted votes \cite{hullermeier2008label}; label-wise
methods predict the position of each label \cite{cheng2013labelwise}. \emph{Instance-based} methods aggregate the
rankings of the nearest neighbours with the Mallows model (IB-Mallows) \cite{cheng2009decision} or the Plackett--Luce
model (IB-PL) \cite{cheng2010label}. Label ranking trees (LRT) \cite{cheng2009decision} use the same aggregation in
their leaves, and they are the basis of several \emph{ensembles}: bagged trees \cite{aledo2017tackling}, label ranking
forests (LR-RF) \cite{zhou2018random} and ensembles of distance-based trees (DLRT) \cite{rodrigo2024ensembles}.
BoostLR \cite{dery2020boostlr} is a boosting ensemble for label ranking, LROTree \cite{rodrigo2024oblique} uses oblique
splits, and GMSNB-LR \cite{rodrigo2021mixture} is based on mixtures of probabilistic graphical models. Korba et al.\
\cite{korba2018structured} treat label ranking as structured prediction with ranking embeddings, and Fotakis et al.\
\cite{fotakis2022label} as nonparametric regression. Most of these methods can also learn from incomplete training
rankings \cite{cheng2009decision,cheng2010label,zhou2018random}. Recent work studies the calibration of label rankers
\cite{thies2026calibrated} and partial label ranking with multi-output regression (MORE-PLR), which also reports label
ranking results \cite{thies2026moreplr}. Reference implementations of several classic methods are in scikit-lr
\cite{scikitlr}.

\subsection{Tabular Foundation Models}

Prior-data fitted networks \cite{muller2022transformers} learn to approximate Bayesian prediction by training a
transformer on datasets sampled from a prior. TabPFN \cite{hollmann2023tabpfn} applied this idea to small
classification tables, and TabPFN~v2 \cite{hollmann2025accurate} extended it to regression and to larger datasets;
TabPFN-3.5 \cite{jaeger2026tabpfn35} is the version we use. TabICL \cite{qu2025tabicl} and its successor TabICLv2
\cite{qu2026tabiclv2} are related in-context learners built for larger tables. Such models now match or beat tuned gradient-boosted trees \cite{erickson2025tabarena},
long the strongest learners on tabular data \cite{grinsztajn2022why}. Their use beyond plain classification and
regression is still being explored, and label ranking has not been studied.

\section{Label Ranking with a Tabular Foundation Model}
\label{sec:method}

\subsection{Reductions}

\paragraph{Pairwise comparison.} For each pair of labels $i < j$, RPC builds the training set of the instances that
rank both labels, with target $1$ when $\lambda_i$ is ranked above $\lambda_j$. A binary classifier trained on it
estimates $P_{ij}(x) = P(\lambda_i \succ \lambda_j \mid x)$, and $P_{ji} = 1 - P_{ij}$. A test instance's labels are
then ranked by their weighted votes $s_i(x) = \sum_{j \neq i} P_{ij}(x)$ \cite{hullermeier2008label}, with ties broken
by label index. When a pair's training set is empty, $P_{ij} = 1/2$; when it holds one class only, $P_{ij}$ is that
constant. With TabPFN as the classifier, each of the $K(K-1)/2$ binary problems is solved in context: its training
rows are the model's context, and no parameter is updated.

\paragraph{Label-wise regression.} LW fits one regressor per label on its position and ranks the labels by their
predicted positions \cite{cheng2013labelwise}. It needs $K$ fits instead of $K(K-1)/2$, but it requires complete
training rankings.

\paragraph{Base learners and the main method.} We use the TabPFN-3.5 classifier and regressor (package
\texttt{tabpfn} 9.0.0) with their default settings and a fixed seed, without tuning or preprocessing of our own.
TabPFN's main method is RPC. On the four datasets with more than 10,000 rows it is LW, which needs far fewer fits and
was as accurate as RPC on the first ten datasets we ran (mean $\tau$ 0.806 against 0.805); this choice was fixed before
any result on those four datasets. To test whether the results hold beyond TabPFN, we also run TabICLv2
\cite{qu2026tabiclv2} (package \texttt{tabicl} 2.2.0, its default checkpoints and settings) in TabPFN's place, with
the same reductions and the same main method per dataset.

\subsection{Incomplete Training Rankings}

RPC needs no change for incomplete rankings: each pair learns from the instances that rank both of its labels. When
each label is missing independently with probability $p$, a pair keeps about $(1-p)^2$ of the rows: 49\% at $p = 0.3$
and 16\% at $p = 0.6$. Incomplete rankings therefore test learning from few rows, where in-context learning is expected
to be strongest.

Two alternatives use more of the data, and Section~\ref{sec:analysis} analyses both. \emph{Pooled} pairwise learning
fits one model on all observed comparisons, with the pair encoded as $e_i - e_j$ among the features, which is the
Bradley--Terry form \cite{bradley1952rank}. \emph{Completion} first fills in each training ranking: cross-fitted pooled
probabilities place the missing labels, one at a time, at the position of highest pairwise likelihood among the labels
already placed, which keeps the observed order; RPC then learns from the completed rankings. We also fine-tune the
pooled TabPFN on the task's comparisons with the \texttt{tabpfn} package's fine-tuning wrapper (30 epochs, learning
rate $10^{-5}$, early stopping with patience 8), against a control that runs the same wrapper with zero epochs.

\section{Experimental Setup}
\label{sec:setup}

\subsection{Datasets}

We use the 21 datasets of the standard benchmark (Table~\ref{tab:complete}), downloaded from OpenML
\cite{vanschoren2014openml} in the versions uploaded by the authors of scikit-lr. Sixteen are semi-synthetic
\cite{cheng2009decision}: classification datasets whose labels are ranked by the class probabilities of a naive Bayes
classifier, and regression datasets in which some numeric attributes become labels, ranked by their values. Five are
real-world yeast gene-expression data \cite{hullermeier2008label}. Several papers list the semi-synthetic datasets with
about 1.8 times as many rows as OpenML; BoostLR's paper \cite{dery2020boostlr} lists the OpenML counts, and scikit-lr's
implementations reproduce the published results closely on the OpenML data, so we take the data to be the same.

\subsection{Protocol}

We follow the benchmark's protocol: five repetitions of 10-fold cross-validation, repetition $r$ with a shuffled split
seeded by $r$. Kendall's $\tau$ is computed per test instance, averaged per fold and then over the 50 folds. For
incomplete rankings, in each training fold every label of every training ranking is removed independently with
probability 0.3 or 0.6, while the test rankings stay complete \cite{cheng2009decision}; the removal seed depends on the
repetition and the fold, as in scikit-lr's reproductions. These experiments use the 12 small and medium datasets with
published incomplete-ranking results (Table~\ref{tab:incomplete}); the four large ones are left out for cost, because
LW cannot learn from incomplete rankings. TabPFN and TabICLv2 ran on NVIDIA RTX 4090 GPUs, LightGBM on CPUs.

\subsection{Published Results and Baselines}

For each dataset and setting, the reference is the best Kendall's $\tau$ published in eleven papers
\cite{hullermeier2008label,cheng2009decision,cheng2010label,cheng2013labelwise,zhou2018random,korba2018structured,dery2020boostlr,rodrigo2021mixture,rodrigo2024oblique,rodrigo2024ensembles,thies2026moreplr},
each compared at its published precision. Where a paper reports several variants of a method, all of them enter this
maximum, which makes it a demanding reference: no single published method attains it on every dataset. We read every
value from the original paper. This corrected several errors in an earlier compilation \cite{fotakis2022label}: for
example, LR-RF's result on vowel is 0.867 \cite{zhou2018random}, not 0.97, and the BoostLR column there repeats RPC's
results on three yeast datasets. Our table of published results, with the source table of every value, is part of the
code repository.

Our own baseline is RPC with LightGBM on all 21 datasets, with default settings on complete rankings. With incomplete
rankings we give it smaller leaves (at least 5 rows), the better of two settings in a preliminary run, which favours the
baseline. To see whether tuning closes the gap, we also tune it on the training rows only: in each training fold, an
inner 3-fold cross-validation chooses one of 12 settings (at least 2, 5 or 20 rows per leaf; 7 or 31 leaves; 100 trees
with learning rate 0.1 or 300 with 0.03) by Kendall's $\tau$ on the observed labels, and RPC is refitted on the whole
fold with that setting.

\subsection{Statistical Tests}

We compare methods by Friedman's test \cite{friedman1937use} with Iman and Davenport's $F$ statistic
\cite{iman1980approximations}, followed by Holm's procedure \cite{holm1979simple} with TabPFN as the control, at
$\alpha = 0.05$ \cite{demsar2006statistical,garcia2008extension}. There are four tests: (1)~complete rankings on the
16 semi-synthetic datasets, with 14 methods; (2)~complete rankings on all 21 datasets, with the six methods reported on
all of them; (3) and (4)~30\% and 60\% of the labels removed, on the 12 datasets, with 12 methods each. Two rules were
fixed in advance. A method enters a test only if its paper reports every dataset of the test. Of several variants of
one method in one paper, the variant with the best mean $\tau$ on the test's datasets enters, that is, the strongest
competitor. Published values are used as published.

\section{Results}
\label{sec:results}

\begin{table}[t]
\centering
\caption{Kendall's $\tau$ with complete training rankings (mean over 5 $\times$ 10-fold cross-validation). $n$: rows,
$d$: features, $K$: labels. ``LightGBM'' is RPC with LightGBM; ``Best published'' is the highest value published for
the dataset, with its method and source. $^\dagger$: TabPFN's main method is LW. The best value per row is in bold.}
\label{tab:complete}
\scriptsize
\setlength{\tabcolsep}{3.5pt}
\begin{tabular}{@{}lrrrllll@{}}
\toprule
Dataset & $n$ & $d$ & $K$ & TabPFN & LightGBM & \multicolumn{2}{l}{Best published} \\
\midrule
\multicolumn{8}{@{}l}{\emph{Semi-synthetic}} \\
authorship & 841 & 70 & 4 & \textbf{0.950} & 0.944 & 0.948 & LROTree~\cite{rodrigo2024oblique} \\
bodyfat & 252 & 7 & 7 & 0.281 & 0.202 & \textbf{0.285} & RPC~\cite{zhou2018random} \\
calhousing & 20640 & 4 & 4 & \textbf{0.561}$^\dagger$ & 0.473 & 0.476 & bagged LRT~\cite{zhou2018random} \\
cpu & 8192 & 6 & 5 & \textbf{0.546} & 0.529 & 0.524 & bagged LRT~\cite{zhou2018random} \\
elevators & 16599 & 9 & 9 & \textbf{0.825}$^\dagger$ & 0.795 & 0.809 & LROTree~\cite{rodrigo2024oblique} \\
fried & 40768 & 9 & 5 & 0.991$^\dagger$ & 0.992 & \textbf{0.999} & CC/RPC~\cite{zhou2018random} \\
glass & 214 & 9 & 6 & \textbf{0.912} & 0.908 & 0.910 & bagged DLRT~\cite{rodrigo2024ensembles} \\
housing & 506 & 6 & 6 & \textbf{0.853} & 0.828 & 0.832 & BoostLR~\cite{dery2020boostlr} \\
iris & 150 & 4 & 3 & 0.980 & 0.959 & \textbf{0.985} & LROTree~\cite{rodrigo2024oblique} \\
pendigits & 10992 & 16 & 10 & \textbf{0.988}$^\dagger$ & 0.983 & 0.976 & MORE-PLR~\cite{thies2026moreplr} \\
segment & 2310 & 18 & 7 & \textbf{0.984} & 0.981 & 0.976 & MORE-PLR~\cite{thies2026moreplr} \\
stock & 950 & 5 & 5 & \textbf{0.932} & 0.919 & 0.927 & IBLR~\cite{cheng2009decision} \\
vehicle & 846 & 18 & 4 & \textbf{0.916} & 0.903 & 0.890 & ridge Kemeny~\cite{korba2018structured} \\
vowel & 528 & 10 & 11 & \textbf{0.941} & 0.924 & 0.920 & ridge Kemeny~\cite{korba2018structured} \\
wine & 178 & 13 & 3 & \textbf{0.964} & 0.942 & 0.956 & LRT forest~\cite{rodrigo2024ensembles} \\
wisconsin & 194 & 16 & 16 & \textbf{0.651} & 0.579 & 0.633 & RPC~\cite{zhou2018random} \\
\multicolumn{8}{@{}l}{\emph{Real-world}} \\
cold & 2465 & 24 & 4 & \textbf{0.260} & 0.240 & 0.221 & RPC~\cite{hullermeier2008label} \\
diau & 2465 & 24 & 7 & \textbf{0.361} & 0.338 & 0.332 & RPC~\cite{hullermeier2008label} \\
dtt & 2465 & 24 & 4 & \textbf{0.215} & 0.175 & 0.174 & RPC~\cite{hullermeier2008label} \\
heat & 2465 & 24 & 6 & \textbf{0.171} & 0.149 & 0.125 & RPC~\cite{hullermeier2008label} \\
spo & 2465 & 24 & 11 & \textbf{0.197} & 0.161 & 0.149 & IBLR~\cite{rodrigo2021mixture,rodrigo2024oblique} \\
\midrule
Mean & & & & 0.690 & 0.663 & 0.669 & \\
\bottomrule
\end{tabular}

\end{table}

\subsection{Complete Rankings}

Table~\ref{tab:complete} compares TabPFN with the best published result per dataset. TabPFN reaches or exceeds it on
18 of the 21 datasets, with a mean margin of $+0.021$. The three exceptions are close: iris (0.980 against LROTree's
0.985), bodyfat (0.281 against RPC's 0.285) and fried (0.991 against 0.999). The largest gains are on the real-world
yeast datasets, $+0.029$ to $+0.048$ (mean $+0.041$, against $+0.014$ on the semi-synthetic ones), and on calhousing
($+0.085$). On these datasets the label ranking is hard and the published values are low (Kendall's $\tau$ between
0.13 and 0.48), so they leave the most room for a better base learner. For scale, the standard deviation of TabPFN's
$\tau$ over the 50 folds is 0.021 on average.

\begin{table}[t]
\centering
\caption{Average ranks in the four Friedman tests (1 = best). Published methods enter with their best variant per test.
$^*$: significantly worse than TabPFN (Holm, $\alpha = 0.05$); --: not reported on every dataset of the test.}
\label{tab:ranks}
\footnotesize
\setlength{\tabcolsep}{5pt}
\begin{tabular}{@{}lllll@{}}
\toprule
 & \multicolumn{2}{c}{Complete} & \multicolumn{2}{c}{Labels removed} \\
\cmidrule(lr){2-3}\cmidrule(l){4-5}
Method & 16 semi-synth. & 21 datasets & 30\% & 60\% \\
\midrule
TabPFN & \textbf{1.31} & \textbf{1.10} & \textbf{1.25} & \textbf{1.83} \\
RPC-LightGBM & 4.19 & 2.71$^*$ & 4.08 & 5.42 \\
DLRT ensembles & 4.44 & 3.48$^*$ & 4.75 & 4.50 \\
BoostLR & 6.44$^*$ & 4.14$^*$ & -- & -- \\
LROTree & 6.59$^*$ & 4.48$^*$ & 10.67$^*$ & 11.75$^*$ \\
LR-RF & 7.09$^*$ & -- & 3.75 & 3.17 \\
bagged LRT & 7.50$^*$ & -- & 5.58$^*$ & 4.33 \\
IB-PL & 8.28$^*$ & -- & 6.88$^*$ & 7.83$^*$ \\
IB-Mallows & 8.34$^*$ & -- & 7.75$^*$ & 8.54$^*$ \\
GMSNB-LR & 9.03$^*$ & 5.10$^*$ & -- & -- \\
RPC & 9.59$^*$ & -- & 7.29$^*$ & 6.46$^*$ \\
CC & 9.62$^*$ & -- & 7.58$^*$ & 7.29$^*$ \\
LRT & 10.69$^*$ & -- & 9.00$^*$ & 9.00$^*$ \\
LL & 11.88$^*$ & -- & 9.42$^*$ & 7.88$^*$ \\
\midrule
$N \times k$ & 16 $\times$ 14 & 21 $\times$ 6 & 12 $\times$ 12 & 12 $\times$ 12 \\
Friedman $p$ & $<10^{-18}$ & $<10^{-17}$ & $<10^{-16}$ & $<10^{-18}$ \\
\bottomrule
\end{tabular}

\end{table}

Table~\ref{tab:ranks} gives the rank tests. Friedman's test rejects equal performance in all four tests ($p <
10^{-15}$). With complete rankings, TabPFN has the best average rank on the 16 semi-synthetic datasets (1.31, against
4.19 for RPC-LightGBM and 4.44 for the DLRT ensembles, the best published method) and on all 21 datasets (1.10). It is
significantly better than 11 of the 12 published methods in the first test and than all five other methods in the
second. In the first test, the differences to RPC-LightGBM ($p = 0.052$) and to the DLRT ensembles ($p = 0.035$,
above Holm's threshold) are not significant.

\begin{table}[t]
\centering
\caption{Kendall's $\tau$ with 30\% and 60\% of the training labels removed (mean over 5 $\times$ 10-fold
cross-validation). ``LightGBM'' is RPC with LightGBM (leaves of at least 5 rows). Sources of the published values:
IBLR \cite{cheng2009decision}; LR-RF, bagged LRT, CC, LL and RPC \cite{zhou2018random}; MORE-PLR
\cite{thies2026moreplr}. The best value per setting and row is in bold.}
\label{tab:incomplete}
\scriptsize
\setlength{\tabcolsep}{2.5pt}
\begin{tabular}{@{}lllllll@{}}
\toprule
 & \multicolumn{3}{c}{30\% removed} & \multicolumn{3}{c}{60\% removed} \\
\cmidrule(lr){2-4}\cmidrule(l){5-7}
Dataset & TabPFN & LightGBM & Best published & TabPFN & LightGBM & Best published \\
\midrule
authorship & \textbf{0.944} & 0.919 & 0.932 IBLR & \textbf{0.934} & 0.882 & 0.920 IBLR \\
bodyfat & 0.261 & 0.181 & \textbf{0.272} RPC & 0.163 & 0.146 & \textbf{0.241} LL \\
cpu & \textbf{0.541} & 0.517 & 0.517 bagged LRT & \textbf{0.529} & 0.492 & 0.511 LR-RF \\
glass & 0.881 & 0.864 & \textbf{0.893} MORE-PLR & 0.834 & 0.800 & \textbf{0.867} LR-RF \\
housing & \textbf{0.829} & 0.785 & 0.789 LR-RF & 0.769 & 0.695 & \textbf{0.776} LR-RF \\
iris & 0.962 & 0.938 & \textbf{0.964} MORE-PLR & 0.926 & 0.839 & \textbf{0.959} LR-RF \\
segment & \textbf{0.978} & 0.970 & 0.972 MORE-PLR & \textbf{0.965} & 0.952 & 0.964 MORE-PLR \\
stock & \textbf{0.924} & 0.900 & 0.922 LR-RF & 0.896 & 0.868 & \textbf{0.912} LR-RF \\
vehicle & \textbf{0.892} & 0.876 & 0.877 MORE-PLR & 0.857 & 0.833 & \textbf{0.863} MORE-PLR \\
vowel & \textbf{0.913} & 0.883 & 0.864 MORE-PLR & \textbf{0.834} & 0.800 & 0.822 MORE-PLR \\
wine & \textbf{0.955} & 0.906 & 0.952 LR-RF & 0.922 & 0.815 & \textbf{0.926} LR-RF \\
wisconsin & \textbf{0.628} & 0.543 & 0.617 CC & 0.547 & 0.474 & \textbf{0.566} CC \\
\midrule
Mean & 0.809 & 0.773 & 0.798 & 0.765 & 0.716 & 0.777 \\
\bottomrule
\end{tabular}

\end{table}

\subsection{Incomplete Rankings}

With 30\% of the labels removed (Table~\ref{tab:incomplete}), TabPFN reaches or exceeds the best published result on 9
of the 12 datasets, with a mean margin of $+0.011$. It has the best average rank (1.25, against 3.75 for LR-RF) and is
significantly better than 8 of the 11 other methods; LR-RF, the DLRT ensembles and RPC-LightGBM are not separated from
it. With 60\% removed, TabPFN still has the best average rank (1.83, against 3.17 for LR-RF) and is significantly
better than 7 of the 11, but per dataset it reaches the best published result on only 4 of 12 (mean margin
$-0.013$). Here LR-RF is ahead on iris, wine, glass, housing and stock, MORE-PLR on vehicle, and the simple CC and LL
methods on wisconsin and bodyfat. LR-RF is remarkably robust to missing labels: on iris it loses only 0.007 between
complete rankings and 60\% removed \cite{zhou2018random}. A likely reason for the difference is that RPC trains each
pair on the 16\% of the rows that rank both of its labels, while LR-RF aggregates all incomplete rankings that reach a
leaf. Since the reference takes the best of many methods per dataset, while TabPFN is a single method, it still ranks
first overall.

\subsection{Comparison with Gradient Boosting}

With LightGBM in RPC, TabPFN wins on 20 of the 21 datasets with complete rankings (the exception is fried, by 0.001,
where TabPFN uses LW) and on all 12 datasets with 30\% and with 60\% of the labels removed. The mean margin grows as
labels are removed: $+0.026$ with complete rankings, $+0.036$ at 30\% and $+0.048$ at 60\%. This is the pattern
expected from in-context learning, whose advantage is largest on small training sets: the sparser the supervision per
pair, the more TabPFN gains over gradient boosting. RPC-LightGBM itself is a strong baseline; it ranks second in both
complete-ranking tests. So most of the gain over the published methods is due to the foundation model, not to the
reduction.

\begin{table}[t]
\centering
\caption{Learning curve on the 12 datasets of Table~\ref{tab:incomplete} with complete rankings (one 10-fold
cross-validation, the first repetition): mean Kendall's $\tau$ of RPC-TabPFN and of the better LightGBM setting per
dataset and size, their mean margin, and the number of datasets on which TabPFN is ahead.}
\label{tab:learning}
\footnotesize
\setlength{\tabcolsep}{5pt}
\begin{tabular}{@{}lllll@{}}
\toprule
Training rows & TabPFN & LightGBM & Margin & TabPFN ahead \\
\midrule
10\% & 0.721 & 0.676 & $+0.045$ & 11 of 12 \\
25\% & 0.778 & 0.738 & $+0.040$ & 12 of 12 \\
50\% & 0.806 & 0.773 & $+0.033$ & 12 of 12 \\
100\% & 0.824 & 0.802 & $+0.023$ & 12 of 12 \\
\bottomrule
\end{tabular}

\end{table}

\begin{figure}[t]
\centering
\includegraphics[width=0.62\textwidth]{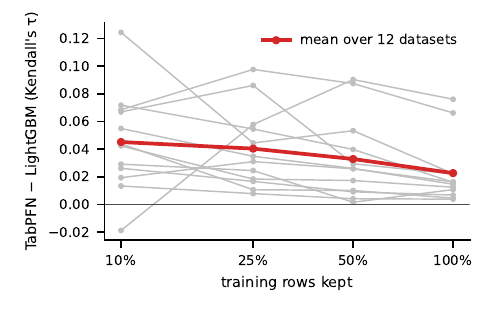}
\caption{TabPFN's margin over the better LightGBM setting per dataset (grey) and on average (red), as the share of
training rows shrinks.}
\label{fig:learning}
\end{figure}

Fewer training rows make supervision sparser in another way. On the 12 datasets of Table~\ref{tab:incomplete}, with
complete rankings, we kept 10\%, 25\% and 50\% of the rows of each training fold (nested subsets; the test folds are
unchanged) and compared RPC-TabPFN with RPC-LightGBM. For LightGBM we take the better of two settings, default leaves
and leaves of at least 5 rows, per dataset and size, picked on the test folds, which favours LightGBM; with default
settings it collapses on the smallest samples (mean $\tau$ 0.500 at 10\%). Table~\ref{tab:learning} and
Fig.~\ref{fig:learning} show the result. TabPFN's margin grows steadily as rows are removed, from $+0.023$ with all
rows to $+0.045$ with 10\%, and it is larger at 10\% than with all rows on 11 of the 12 datasets. TabPFN is ahead at
every size except on bodyfat at 10\%, where it falls 0.019 behind with about 23 training rows for 7 labels.

\subsection{A Second Foundation Model and a Tuned Baseline}

\begin{table}[t]
\centering
\caption{Mean Kendall's $\tau$ of the main method with TabPFN and with TabICLv2 in its place, and of RPC-LightGBM with
the fixed settings of Tables~\ref{tab:complete} and~\ref{tab:incomplete} and tuned on the training folds (one 10-fold
cross-validation, the first repetition; number of datasets in parentheses).}
\label{tab:robustness}
\footnotesize
\setlength{\tabcolsep}{5pt}
\begin{tabular}{@{}llll@{}}
\toprule
 & Complete (21) & 30\% removed (12) & 60\% removed (12) \\
\midrule
TabPFN & \textbf{0.688} & 0.807 & \textbf{0.767} \\
TabICLv2 & 0.684 & \textbf{0.808} & 0.766 \\
LightGBM, fixed settings & 0.663 & 0.774 & 0.721 \\
LightGBM, tuned & 0.665 & 0.776 & 0.719 \\
\bottomrule
\end{tabular}

\end{table}

Two further runs on the first repetition of the cross-validation address the obvious objections
(Table~\ref{tab:robustness}). First, the result is not specific to TabPFN. With TabICLv2 in its place, the main method
performs almost identically: in RPC with complete rankings, TabICLv2 is within 0.006 of TabPFN on all 17 datasets, and
its lead over LightGBM grows in the same way, from $+0.021$ with complete rankings to $+0.033$ and $+0.044$ with 30\%
and 60\% of the labels removed. It beats LightGBM on 19 of the 21 datasets with complete rankings and on all 12 in both
incomplete settings. Its one weakness is LW on the four large datasets, where its regressor falls behind TabPFN's
(calhousing $-0.055$). Second, tuning does not close the gap. RPC-LightGBM tuned on the training folds is barely
better than with the fixed settings: $+0.002$ with complete rankings, and with labels removed it lands between the two
fixed settings. No single setting dominates; the defaults were chosen in a fifth of the folds. TabPFN beats the tuned
model on 20 of the 21 datasets with complete rankings (fried, by 0.001, is again the exception), on all 12 with 30\%
of the labels removed and on 11 of 12 with 60\% removed (bodyfat), and its margin grows from $+0.023$ to $+0.031$ and
$+0.049$.

\section{Analysis}
\label{sec:analysis}

\subsection{Pairwise Probabilities}

\begin{table}[t]
\centering
\caption{Quality of the pairwise probabilities of RPC on 17 datasets (5 $\times$ 10-fold cross-validation): sub-2
expected calibration error \cite{thies2026calibrated}, with absolute and with Jeffreys discrepancy, the pairwise Brier
score (lower is better), and sharpness, the mean $|P_{ij} - 1/2|$. ``lowest'': number of datasets on which the method
is lowest.}
\label{tab:calibration}
\footnotesize
\setlength{\tabcolsep}{2.8pt}
\begin{tabular}{@{}llllllll@{}}
\toprule
 & \multicolumn{2}{c}{Sub-2 ECE} & \multicolumn{2}{c}{Sub-2 ECE, Jeffreys} & \multicolumn{2}{c}{Brier score} & Sharpness \\
\cmidrule(lr){2-3}\cmidrule(lr){4-5}\cmidrule(lr){6-7}\cmidrule(l){8-8}
Method & mean & lowest & mean & lowest & mean & lowest & mean \\
\midrule
RPC-TabPFN & \textbf{0.058} & 8 & \textbf{0.060} & 7 & \textbf{0.108} & 17 & 0.325 \\
RPC-LightGBM & 0.091 & 2 & 0.143 & 0 & 0.126 & 0 & 0.372 \\
RPC-DT-Platt & 0.096 & 7 & 0.083 & 10 & 0.152 & 0 & 0.212 \\
\bottomrule
\end{tabular}

\end{table}

RPC's pairwise probabilities say how sure the model is about each pair, which matters when rankings are used for
decisions. Table~\ref{tab:calibration} evaluates them with the sub-2 calibration error of Thies et
al.~\cite{thies2026calibrated}, the mean binary calibration error over the label pairs, and with the pairwise Brier
score \cite{brier1950verification}. We compare RPC with TabPFN, with LightGBM, and with decision trees calibrated by
Platt scaling \cite{platt1999probabilistic}, the best-calibrated model in Thies et al.'s study, on the 17 datasets on
which RPC-TabPFN is the main method. TabPFN has the lowest mean calibration error and the lowest Brier score on every
dataset. Per dataset, however, the calibrated trees have the lowest calibration error almost as often as TabPFN, and
more often with Jeffreys discrepancy. Their wins are on the seven noisiest datasets (the five yeast datasets, bodyfat
and wisconsin), where their probabilities are the closest to $1/2$ of the three methods: calibrated, but
uninformative. TabPFN's probabilities are thus the best by a proper scoring rule, but not uniformly the best
calibrated.

\subsection{Pooling, Completion and Fine-Tuning}

\begin{table}[t]
\centering
\caption{Mean Kendall's $\tau$ over the 12 datasets of Table~\ref{tab:incomplete} for alternatives to RPC (one 10-fold
cross-validation, the first repetition). Last column: incomplete-ranking cells (12 datasets $\times$ 2 settings) on
which the method beats RPC-TabPFN.}
\label{tab:variants}
\footnotesize
\setlength{\tabcolsep}{4pt}
\begin{tabular}{@{}lllll@{}}
\toprule
 & & \multicolumn{2}{c}{Labels removed} & \\
\cmidrule(lr){3-4}
Method & Complete & 30\% & 60\% & Beats RPC-TabPFN \\
\midrule
RPC-TabPFN & \textbf{0.824} & 0.807 & 0.767 &  \\
Pooled TabPFN & \textbf{0.824} & 0.808 & 0.778 & 14 of 24 \\
Completed RPC-TabPFN & -- & \textbf{0.810} & 0.780 & 15 of 24 \\
Pooled TabPFN, fine-tuned & -- & 0.807 & \textbf{0.781} & 16 of 24 \\
Pooled TabPFN, zero epochs & -- & 0.808 & 0.780 & 15 of 24 \\
\midrule
RPC-LightGBM & 0.792 & 0.774 & 0.721 & 1 of 24 \\
Pooled LightGBM & 0.784 & 0.765 & 0.715 & 2 of 24 \\
Completed RPC-LightGBM & -- & 0.770 & 0.719 & 1 of 24 \\
\bottomrule
\end{tabular}

\end{table}

RPC discards most of the data when labels are missing. Table~\ref{tab:variants} tests the alternatives of
Section~\ref{sec:method} on the first repetition of the cross-validation. Pooling all comparisons in one TabPFN gains
$+0.011$ on average with 60\% of the labels removed and ties with RPC elsewhere. It helps where pairs have few rows
(bodyfat $+0.069$, vowel $+0.044$, glass $+0.025$ at 60\%) and costs where there are many pairs: on wisconsin, with
16 labels and 120 pairs, it loses 0.020 to 0.035 in every setting. Completing the training rankings is more robust:
$+0.012$ at 60\% on average, with gains up to $+0.065$ (bodyfat) and losses of at most 0.010. Neither closes the gap to
LR-RF on iris, glass and stock, and neither helps LightGBM. Fine-tuning the pooled TabPFN on the task's comparisons
adds nothing measurable: it beats the zero-epoch control on 8 of 24 cells, and the per-cell differences lie between
$-0.008$ and $+0.007$. In 87 of the 240 fine-tuning runs, validation never improved on the initial weights, which
early stopping restored. On these data, in-context learning is hard to improve on with the task's own labels.

\subsection{Runtime}

TabPFN trades training for inference. One 10-fold cross-validation of TabPFN's main method took a median of 324~s
(59~s to 39~min) on an RTX 4090 shared by three processes, against 7.7~s (0.3 to 68~s) for RPC-LightGBM and seconds to
minutes for scikit-lr's IBLR, IB-PL and LRT on a laptop CPU; tuning LightGBM on the training folds multiplied its time
by a median of 94. The cost of TabPFN grows with the number of pairs, $K(K-1)/2$, which
makes LW attractive for many labels and many rows. Since nothing is tuned, this is the full cost of the method.
TabICLv2 is faster: under the same conditions, its complete-ranking runs took about a fifth of TabPFN's time.

\section{Limitations}
\label{sec:limitations}

With 60\% of the labels removed, label ranking forests remain stronger on several datasets; a reduction that uses
every observed comparison without diluting the many-pair case, or a foundation model pre-trained on rankings, is a
natural next step. TabPFN needs a GPU and costs more inference time than tree ensembles, especially with many labels.
The checks with TabICLv2 and with tuned LightGBM use one of the five repetitions of the cross-validation; other
foundation models, or larger tuning budgets, may give different margins, and TabICLv2's weaker regressor shows that LW
depends more on the choice of model than RPC does. Finally, the benchmark is old and
mostly semi-synthetic, its rankings derived from classification and regression data; new, natively ranked datasets
would make the comparison more informative for all methods.

\section{Conclusion}
\label{sec:conclusion}

A tabular foundation model, used without training or tuning as the base learner of the classic label ranking
reductions, achieves the best average rank against the methods developed for label ranking over the past fifteen
years, with complete and with incomplete training rankings. The gain is the foundation model's: in the same reduction,
it beats gradient boosting, even when the boosting is tuned, by a margin that grows as supervision becomes sparser,
whether labels or training rows are removed; a second foundation model, TabICLv2, performs on par; and TabPFN's
pairwise probabilities have the lowest Brier score. Additions specific to label ranking add little on top of in-context learning. For
practitioners, RPC with TabPFN is a strong default for label ranking; for the field, these results set a new reference
point and suggest that the next gains will come from foundation models adapted to rankings. Code and the checked table
of published results are available at \url{https://github.com/goreski/training-free-label-ranking}.

\begin{credits}
\subsubsection{\ackname} This work was supported by the Faculty of Informatics, Juraj Dobrila University of Pula,
under the internal research project FIPU-IP-2026-04, ``Training-free classification with tabular foundation
models''.

\subsubsection{\discintname}
The author has no competing interests to declare that are relevant to the content of this article.
\end{credits}

\bibliographystyle{splncs04}
\bibliography{references}

\begin{thebibliography}{10}
\providecommand{\url}[1]{\texttt{#1}}
\providecommand{\urlprefix}{URL }
\providecommand{\doi}[1]{https://doi.org/#1}

\bibitem{aledo2017tackling}
Aledo, J.A., G{\'a}mez, J.A., Molina, D.: Tackling the supervised label ranking
  problem by bagging weak learners. Information Fusion  \textbf{35},  38--50
  (2017)

\bibitem{scikitlr}
Alfaro, J.C., et~al.: scikit-lr: Label ranking and partial label ranking in
  {Python}. \url{https://github.com/alfaro96/scikit-lr}, version 0.3.0

\bibitem{bradley1952rank}
Bradley, R.A., Terry, M.E.: Rank analysis of incomplete block designs: {I}.
  {T}he method of paired comparisons. Biometrika  \textbf{39}(3/4),  324--345
  (1952)

\bibitem{brier1950verification}
Brier, G.W.: Verification of forecasts expressed in terms of probability.
  Monthly Weather Review  \textbf{78}(1), ~1--3 (1950)

\bibitem{cheng2010label}
Cheng, W., Dembczy{\'n}ski, K., H{\"u}llermeier, E.: Label ranking methods
  based on the {Plackett-Luce} model. In: Proceedings of the 27th International
  Conference on Machine Learning. pp. 215--222 (2010)

\bibitem{cheng2013labelwise}
Cheng, W., Henzgen, S., H{\"u}llermeier, E.: Labelwise versus pairwise
  decomposition in label ranking. In: Proceedings of the Workshop Lernen,
  Wissen \& Adaptivit{\"a}t (LWA 2013) (2013)

\bibitem{cheng2009decision}
Cheng, W., H{\"u}hn, J., H{\"u}llermeier, E.: Decision tree and instance-based
  learning for label ranking. In: Proceedings of the 26th International
  Conference on Machine Learning. pp. 161--168 (2009)

\bibitem{demsar2006statistical}
Dem{\v{s}}ar, J.: Statistical comparisons of classifiers over multiple data
  sets. Journal of Machine Learning Research  \textbf{7},  1--30 (2006)

\bibitem{dery2020boostlr}
Dery, L., Shmueli, E.: {BoostLR}: A boosting-based learning ensemble for label
  ranking tasks. IEEE Access  \textbf{8},  176023--176032 (2020)

\bibitem{erickson2025tabarena}
Erickson, N., Purucker, L., Tschalzev, A., Holzm{\"u}ller, D., Desai, P.M.,
  Salinas, D., Hutter, F.: {TabArena}: A living benchmark for machine learning
  on tabular data. In: Advances in Neural Information Processing Systems
  (Datasets and Benchmarks Track). vol.~38 (2025)

\bibitem{fotakis2022label}
Fotakis, D., Kalavasis, A., Kontonis, V., Tzamos, C.: Label ranking through
  nonparametric regression. In: Proceedings of the 39th International
  Conference on Machine Learning. Proceedings of Machine Learning Research,
  vol.~162 (2022)

\bibitem{friedman1937use}
Friedman, M.: The use of ranks to avoid the assumption of normality implicit in
  the analysis of variance. Journal of the American Statistical Association
  \textbf{32}(200),  675--701 (1937)

\bibitem{garcia2008extension}
Garc{\'i}a, S., Herrera, F.: An extension on ``statistical comparisons of
  classifiers over multiple data sets'' for all pairwise comparisons. Journal
  of Machine Learning Research  \textbf{9},  2677--2694 (2008)

\bibitem{grinsztajn2022why}
Grinsztajn, L., Oyallon, E., Varoquaux, G.: Why do tree-based models still
  outperform deep learning on typical tabular data? In: Advances in Neural
  Information Processing Systems (Datasets and Benchmarks Track). vol.~35, pp.
  507--520 (2022)

\bibitem{hollmann2023tabpfn}
Hollmann, N., M{\"u}ller, S., Eggensperger, K., Hutter, F.: {TabPFN}: A
  transformer that solves small tabular classification problems in a second.
  In: International Conference on Learning Representations (2023)

\bibitem{hollmann2025accurate}
Hollmann, N., M{\"u}ller, S., Purucker, L., Krishnakumar, A., K{\"o}rfer, M.,
  Hoo, S.B., Schirrmeister, R.T., Hutter, F.: Accurate predictions on small
  data with a tabular foundation model. Nature  \textbf{637}(8045),  319--326
  (2025)

\bibitem{holm1979simple}
Holm, S.: A simple sequentially rejective multiple test procedure. Scandinavian
  Journal of Statistics  \textbf{6}(2),  65--70 (1979)

\bibitem{hullermeier2008label}
H{\"u}llermeier, E., F{\"u}rnkranz, J., Cheng, W., Brinker, K.: Label ranking
  by learning pairwise preferences. Artificial Intelligence
  \textbf{172}(16--17),  1897--1916 (2008)

\bibitem{iman1980approximations}
Iman, R.L., Davenport, J.M.: Approximations of the critical region of the
  {F}riedman statistic. Communications in Statistics -- Theory and Methods
  \textbf{9}(6),  571--595 (1980)

\bibitem{jaeger2026tabpfn35}
J{\"a}ger, B., Erickson, N., Grinsztajn, L., Birkel, F., Fl{\"o}ge, K., et~al.:
  {TabPFN-3.5}: Technical report (2026)

\bibitem{ke2017lightgbm}
Ke, G., Meng, Q., Finley, T., Wang, T., Chen, W., Ma, W., Ye, Q., Liu, T.Y.:
  {LightGBM}: A highly efficient gradient boosting decision tree. In: Advances
  in Neural Information Processing Systems. vol.~30 (2017)

\bibitem{kendall1938new}
Kendall, M.G.: A new measure of rank correlation. Biometrika  \textbf{30}(1/2),
   81--93 (1938)

\bibitem{korba2018structured}
Korba, A., Garcia, A., d'Alch{\'e} Buc, F.: A structured prediction approach
  for label ranking. In: Advances in Neural Information Processing Systems.
  vol.~31 (2018)

\bibitem{muller2022transformers}
M{\"u}ller, S., Hollmann, N., Pineda~Arango, S., Grabocka, J., Hutter, F.:
  Transformers can do {B}ayesian inference. In: International Conference on
  Learning Representations (2022)

\bibitem{platt1999probabilistic}
Platt, J.C.: Probabilistic outputs for support vector machines and comparisons
  to regularized likelihood methods. In: Smola, A.J., Bartlett, P.,
  Sch{\"o}lkopf, B., Schuurmans, D. (eds.) Advances in Large Margin
  Classifiers, pp. 61--74. MIT Press (1999)

\bibitem{qu2025tabicl}
Qu, J., Holzm{\"u}ller, D., Varoquaux, G., Le~Morvan, M.: {TabICL}: A tabular
  foundation model for in-context learning on large data. In: Proceedings of
  the 42nd International Conference on Machine Learning. pp. 50817--50847
  (2025)

\bibitem{qu2026tabiclv2}
Qu, J., Holzm{\"u}ller, D., Varoquaux, G., Le~Morvan, M.: {TabICLv2}: A better,
  faster, scalable, and open tabular foundation model. In: Proceedings of the
  43rd International Conference on Machine Learning (2026)

\bibitem{rodrigo2021mixture}
Rodrigo, E.G., Alfaro, J.C., Aledo, J.A., G{\'a}mez, J.A.: Mixture-based
  probabilistic graphical models for the label ranking problem. Entropy
  \textbf{23}(4), ~420 (2021)

\bibitem{rodrigo2024ensembles}
Rodrigo, E.G., Alfaro, J.C., Aledo, J.A., G{\'a}mez, J.A.: Efficient ensembles
  of distance-based label ranking trees. Expert Systems  \textbf{41}(4),
  e13525 (2024)

\bibitem{rodrigo2024oblique}
Rodrigo, E.G., Alfaro, J.C., Aledo, J.A., G{\'a}mez, J.A.: Label ranking
  oblique trees. Knowledge-Based Systems  \textbf{296},  111882 (2024)

\bibitem{thies2026moreplr}
Thies, S.M.A.R., Alfaro, J.C., Bengs, V.: {MORE-PLR}: Multi-output regression
  employed for partial label ranking. Machine Learning  (2026).
  \doi{10.1007/s10994-025-06913-y}

\bibitem{thies2026calibrated}
Thies, S.M.A.R., Bengs, V., Kaufmann, T., Vollmer, S.J., H{\"u}llermeier, E.:
  Calibrated preference learning: The case of label ranking (2026)

\bibitem{vanschoren2014openml}
Vanschoren, J., van Rijn, J.N., Bischl, B., Torgo, L.: {OpenML}: Networked
  science in machine learning. SIGKDD Explorations  \textbf{15}(2),  49--60
  (2014)

\bibitem{vembu2010label}
Vembu, S., G{\"a}rtner, T.: Label ranking algorithms: A survey. In:
  F{\"u}rnkranz, J., H{\"u}llermeier, E. (eds.) Preference Learning, pp.
  45--64. Springer (2010)

\bibitem{zhou2018random}
Zhou, Y., Qiu, G.: Random forest for label ranking. Expert Systems with
  Applications  \textbf{112},  99--109 (2018)

\end{thebibliography}

\end{document}